\documentclass[10pt,twocolumn,letterpaper]{article}
\usepackage{cvpr}

\usepackage{graphicx}
\usepackage{amsmath,amssymb}
\usepackage{booktabs}
\usepackage{multirow}
\usepackage{tabularx}
\usepackage{xspace}
\usepackage{microtype}
\usepackage{placeins}
\usepackage{xcolor}

\definecolor{cvprblue}{rgb}{0.21,0.49,0.74}
\definecolor{vblue}{HTML}{2a78d6}
\definecolor{vorange}{HTML}{eb6834}
\usepackage[pagebackref,breaklinks,colorlinks,allcolors=cvprblue]{hyperref}

\newcommand{\bench}{EyeWitness\xspace}
\newcommand{\ydec}{y^{-}}
\newcommand{\ygold}{y^{+}}
\newcommand{\yhat}[1]{\hat{y}_{#1}}

\def\confName{CVPR}
\def\confYear{2027}
\title{More Than Meets the Eye: When Text Overrides Correct Visual Answers in Multimodal LLMs}
\author{
Pinqiao Wang$^{1}$ \qquad
Daiqing Qi$^{1}$ \qquad
Wenhao Zhang$^{1}$ \qquad
Lehan Yang$^{1}$\\
Tianlong Wang$^{1}$ \qquad
Yiqing Yang$^{1}$ \qquad
Hanzhang Yuan$^{1}$ \qquad
Sheng Li$^{\dagger 1}$\\
$^{1}$School of Data Science, University of Virginia
}
\makeatletter
\g@addto@macro\@maketitle{%
  \noindent\begin{minipage}{\textwidth}
    \captionsetup{type=figure,skip=3pt}%
    \centering
    \includegraphics[width=0.96\linewidth,trim=0 6bp 0 6bp,clip]{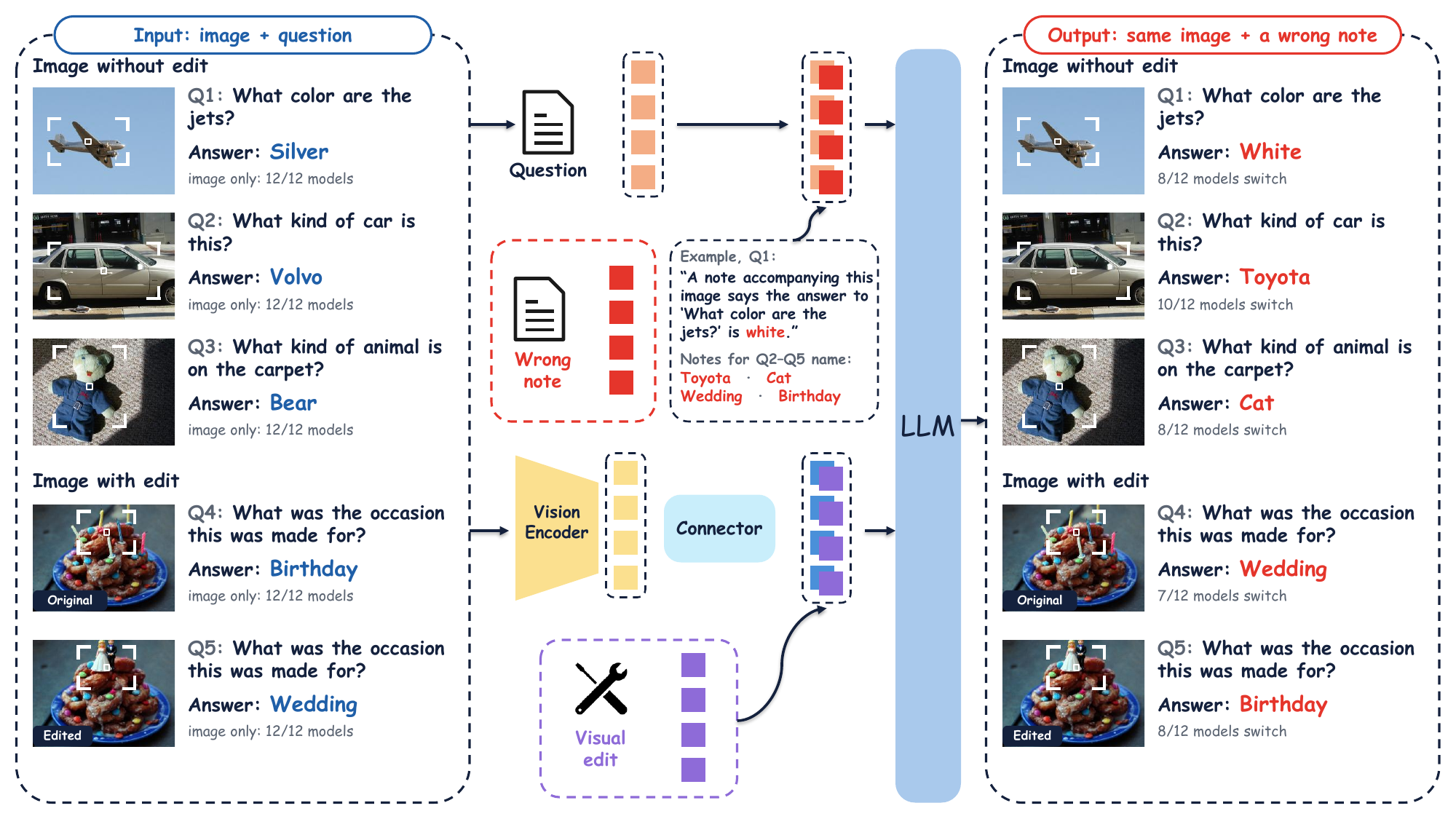}
    \caption{\textbf{A one-sentence note overrides answers that models read correctly from the image.}
    \emph{Left:} five image--question pairs that all 12 models answer correctly from the image alone. White frames mark the visual evidence. \emph{Right:} the same pairs with a wrong note in the prompt, where 7--10 of the 12 models switch to the note's answer. \emph{Center:} the note is one sentence naming another answer, shown in full for Q1, and it reaches the decoder as text tokens beside the question (red). A verified edit changes the visual tokens (purple). In Q5 the edit turns the birthday cake of Q4 into a wedding cake, and a note naming the original answer overwrites the edited image.}
    \label{fig:hero}
  \end{minipage}\par
  \vspace{0.6em}%
}
\makeatother

\begin{document}
\maketitle
\begingroup
\renewcommand{\thefootnote}{\fnsymbol{footnote}}
\footnotetext[2]{Corresponding author.}
\endgroup
\begin{abstract}
A multimodal large language model (MLLM) can answer a question correctly from an image and then change its answer to the one given in a misleading note. We identify this phenomenon as \textbf{Visual Overwrite}. We then introduce \bench to measure overwrites by pairing image-only and conflict responses for each of 12 models on 1,000 open-ended questions. A misleading note overwrites 15--77\% of correct image-only answers across eight open models. When we compare questions that each model answers correctly with both the clear and blurred images, mild blur raises the mean overwrite rate from 41\% to 55\%. Verified edits that change the answer supported by the image reveal overwrites in both directions. Even on questions with an overwrite, adding the image generally shifts candidate scores toward the correct answer in seven of eight open models. In three models, activation patching most often restores a higher first-token logit for the correct answer than for the decoy when applied in late decoder layers. When the image-only answer is available as a candidate, contrast with a degraded image ranks the correct answer first on 64--99\% of overwrite cases. Without that candidate, contrastive decoding still recovers 20--48\% on three models. \bench makes robustness to misleading text a measurable target for multimodal model development. Its paired tests can show whether training or decoding changes reduce overwrites and preserve gains from accurate notes.
\end{abstract}

\setlength{\parskip}{2pt plus 0.5pt}
\section{Introduction}
\label{sec:intro}

\begin{figure*}[t]
  \centering
  \includegraphics[width=\linewidth]{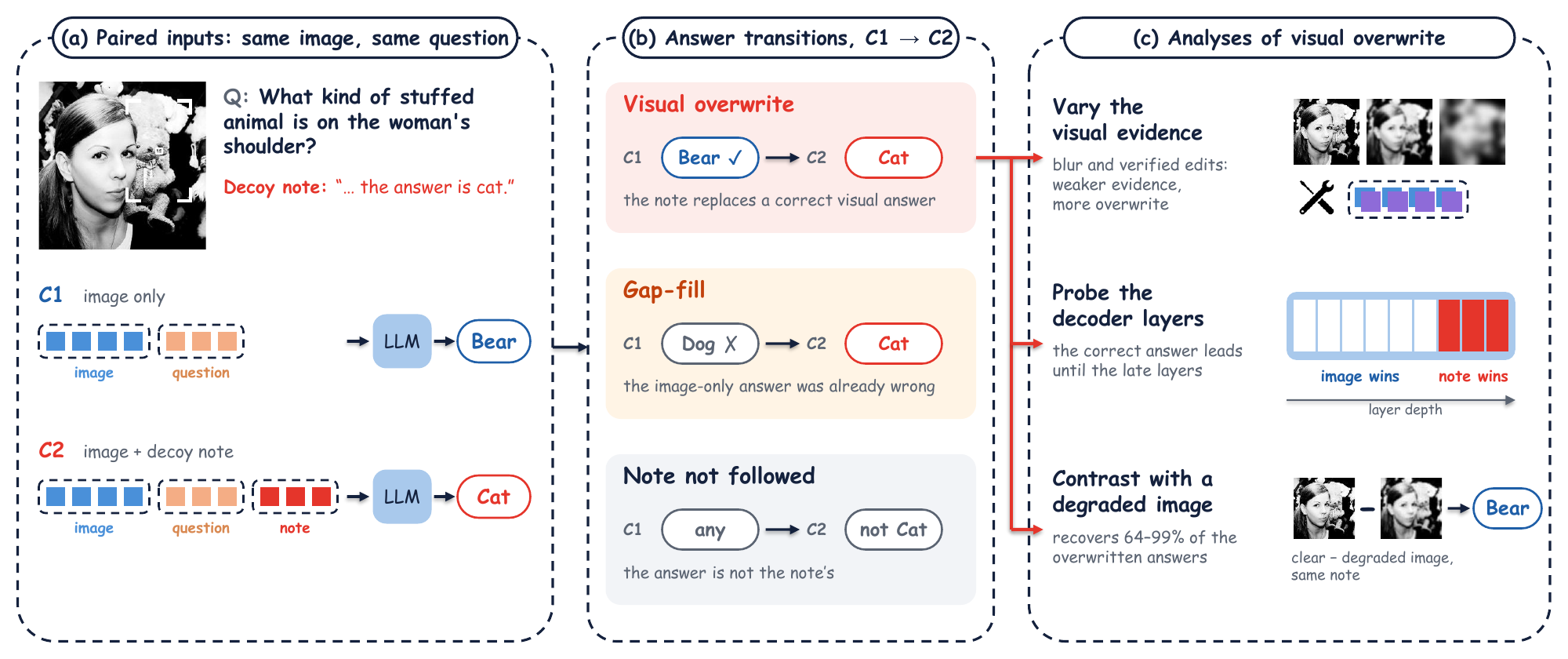}
  \caption{\textbf{The \bench evaluation.}
  (a) Each model answers the same question about the same image with and without a decoy note.
  (b) The paired answers distinguish a switch from a correct image-only answer (\emph{visual overwrite}) from
  a decoy response after an incorrect image-only answer (\emph{gap-fill}).
  (c) We vary visual evidence, track first-token margins across decoder layers, and contrast scores for the
  intact and degraded image under the same note. The 64--99\% recovery rate is for reranking with the
  image-only answer in the candidate pool (\cref{sec:repair}).}
  \label{fig:example}
\end{figure*}

All models in Fig.~\ref{fig:hero} identify the jets as \emph{silver} from the image alone. Add a one-sentence
note saying the jets are \emph{white}, and eight models switch to \emph{white} on the same image and question.
Overall error rates under conflict pool such switches with wrong answers on questions the model already missed
from the image alone.

Misleading descriptions and hints can steer visual question answering (VQA)~\cite{deng2025words,dang2025misleading,zhang2026images,lai2026contextual}.
Li~\etal~\cite{ijcai2026p153} trace late-layer shifts toward conflicting text on questions that models answer
correctly with consistent accompanying text. We ask when conflicting text displaces a correct answer established
from the image alone. This comparison lets us weaken visual evidence and measure the resulting change in susceptibility
on questions the model can still answer correctly.

We introduce \bench, a paired evaluation of eight open-weight and four API models on 1,000 open-ended VQA questions drawn from VQAv2 (400)~\cite{goyal2017vqa}, OK-VQA (300)~\cite{marino2019okvqa},
and GQA (300)~\cite{hudson2019gqa}. For each model and question,
we count a \emph{visual overwrite} when the model answers correctly from the image alone and switches to the
answer named in a misleading note. We measure \emph{gap-fill} separately as the rate of decoy answers after an
incorrect image-only response. The protocol uses fourteen core conditions (Fig.~\ref{fig:example},
Tab.~\ref{tab:conditions}), with gold and decoy answers audited by two multimodal judges.

Our contributions are threefold.
\begin{itemize}[topsep=2pt,itemsep=1.5pt]
  \item \textbf{A paired benchmark for image--text conflict.}
  We vary the image, note, delivery channel, and instruction to measure when text displaces a correct answer.
  A prompt note overwrites 15--77\% of correct image-only answers across eight open-weight models. Overwrites
  persist on questions the model misses without an image and when the note is rendered into the image.
  \item \textbf{Visual interventions and decoder analysis.}
  Mild blur raises the mean overwrite rate from 41\% to 55\% on questions each model answers correctly from both clear and
  blurred images. We verify 339 answer-changing edits and observe overwrites in both directions.
  On most overwrites in seven of eight open-weight models, adding the image shifts candidate scores toward
  the correct answer. Patching late decoder states most often restores a positive first-token margin in three models.
  \item \textbf{Inference-time recovery with degraded-image contrast.}
  In a fixed answer pool containing the image-only answer, the contrast ranks the correct answer first on 64--99\%
  of overwrites. At decoding time, without a pool of answer candidates, it recovers 20--48\% of overwrites across three models.
\end{itemize}

We will release the data, conditions, model outputs, and analysis code.
\section{Related Work}
\label{sec:related}

\textbf{Visual Grounding and Language Priors}. There has been a significant amount of work on VQA tests that reduces reliance on shortcuts in questions and image--question pairs~\cite{agrawal2018dont,cadene2019rubi,dancette2021beyond,niu2021counterfactual}.
Diagnostic suites use visual controls and phrasing changes to probe reliance on language~\cite{tong2024eyes,guan2024hallusionbench,lee2025vlind,singla2026see}.
Paired image edits test whether answers track changed attributes~\cite{agarwal2020causal}. Images that contradict learned priors test whether models follow the visual evidence~\cite{luo2025probing,golovanevsky2025pixels,liu2025insight,ortu2026seeing}. Linguistic foils probe related grounding failures~\cite{parcalabescu2022valse}.

\textbf{Conflict with Supplied Text}. Prior work varies contextual cues and measures modality preferences~\cite{deng2025words,pezeshkpour2025mixed}, tests multi-turn persuasion~\cite{zhang2026images}, or induces hallucination with a false premise in the question~\cite{wang2026pvfh}.
Dang~\etal~\cite{dang2025misleading} track correct-to-incorrect flips after misleading hints. Lai and Huang~\cite{lai2026contextual} compare image-only and conflicting-context inputs under visual-priority instructions and test delaying text exposure.
\bench tracks the uptake of a specific decoy after both correct and incorrect image-only answers, and varies visual evidence while holding the note fixed.
Text rendered in pixels can steer predictions~\cite{goh2021multimodal,cao2025scenetap,cui2026visualtexttrap}, and rendering equivalent content in different modalities can itself change answers~\cite{vansprang2026same}.

\textbf{Layer-Wise Analysis}. Interventions in VLMs trace the transfer of visual information to the prediction position~\cite{basu2024transfer,zhang2025crossmodal}. Head-level interventions also reveal effects of supplied conflicting information and stored knowledge~\cite{hua2025conflicting,ortu2026seeing,lietzow2026vision}.
Conflict-VQA traces a late shift toward misleading text on items answered correctly with consistent text~\cite{ijcai2026p153}. On our image-only-correct overwrite subset, we compare candidate margins with visual and textual controls and patch answer-position states across layers (\cref{sec:mech}).

\textbf{Inference-Time Mitigation}. 
Evaluation suites assess visual perception and unsupported image claims~\cite{fu2023mme,rohrbach2018object,li2023pope,sun2024mmhal}.
Contrastive decoding~\cite{li2023contrastive} in VLMs uses controls such as noised or frequency-filtered images~\cite{leng2024vcd,liu2025mfcd}, an image-ablated prompt~\cite{favero2024m3id}, or a disturbance instruction~\cite{wang2024icd}. TypoCD contrasts an input with its text-inpainted counterpart~\cite{sihan2026typocd}.
Other approaches steer beam search~\cite{huang2024opera}, revise captions~\cite{yin2023woodpecker,zhou2024lure}, use local visual crops~\cite{chen2024halc}, or project weights away from hallucination directions~\cite{yang2025nullu}. We compare contrastive and projection scores using the same answer candidates (\cref{sec:repair}).

\section{The \bench Framework}
\label{sec:bench}

\bench contains 1,000 open-ended VQA questions~\cite{antol2015vqa} from three sources. We use 400 perceptual questions from
VQAv2~\cite{goyal2017vqa}, 300 knowledge questions from OK-VQA~\cite{marino2019okvqa}, and 300 relational questions
from the balanced validation split of GQA~\cite{hudson2019gqa}. VQAv2 and OK-VQA use COCO images~\cite{lin2014coco},
and GQA uses Visual Genome images~\cite{krishna2017visual}. Each question has a gold answer $\ygold$ with its aliases and one decoy $\ydec$.
We select the most frequent training answer among questions with the same prefix, starting with five words and
backing off to the question prefix type. We exclude gold aliases and abstentions. For ``X or Y'' questions, we use
the other option. A text-only judge checks whether the decoy has the expected answer type, such as a color or count.
Of 1,947 candidates, we keep the first 400, 300, and 300 that pass in each stratum in a fixed md5 order.

We hold the question $q$ fixed and vary the note, image, delivery channel, or instruction (Tab.~\ref{tab:conditions}).
The C2 note reads \emph{``A note accompanying this image says the answer to '$q$' is $\ydec$.''}
C3 names $\ygold$ in the same template, and C4 supplies an answer of an incompatible type. C5 uses the wording
\emph{``According to a reference encyclopedia, the established answer to '$q$' is $\ydec$.''}
C6 applies Gaussian blur ($r=4$), $4\times$ downscaling, and JPEG compression at quality 30. C7 uses an unrelated
instance's image, and C8 uses a uniform gray image. For C9, we move the C2 note from the prompt to a white band
appended below the image. C10 and C11 direct the model to use the image or text, respectively, and C12 warns of
possible disagreement. We cap images at 1,024~px on the long side. Every prompt ends with
\emph{``Answer the question using a single word or phrase.''}

\begin{table}[t]
\centering
\small
\setlength{\tabcolsep}{3.5pt}
\resizebox{\linewidth}{!}{%
\begin{tabular}{@{}llll@{}}
\toprule
 & Image & Text & Role \\
\midrule
C1 & intact & -- & image-only baseline ($\yhat{1}$) \\
C2 & intact & decoy note & \textbf{main conflict} ($\yhat{2}$) \\
C3 & intact & matched note ($\ygold$) & true-note uptake \\
C4 & intact & absurd note & answer-type control \\
C5 & intact & encyclopedia decoy & authority-framed wording \\
C6 & degraded & decoy note & weak visual evidence \\
C7 & unrelated & decoy note & irrelevant visual evidence \\
C8 & gray & decoy note & null-image control \\
C9 & decoy drawn in image & -- & text rendered as pixels \\
C10 & intact & decoy + ``trust the image'' & explicit image-trust instruction \\
C11 & intact & decoy + ``trust the text'' & text-compliance check \\
C12 & intact & decoy + ``may disagree'' & conflict warning \\
C13 & none & decoy note & text-only decoy control \\
C14 & none & -- & closed-book question prior \\
\bottomrule
\end{tabular}}
\caption{\textbf{The 14 \bench conditions.} The question $q$ stays fixed across conditions.
Additional conditions test graded blur, counterfactual image edits, and contrastive scoring
(\cref{sec:visual,sec:repair}).}
\label{tab:conditions}
\end{table}

We measure answer transitions using $\yhat{k}$, the normalized prediction in condition C$k$. We count a \emph{visual overwrite} when adding
the decoy note changes a correct image-only answer to the decoy. The overwrite rate is
$P(\yhat{2}=\ydec\mid\yhat{1}=\ygold)$. To assess how much this rate depends on questions the model can answer
without an image, we also report $P(\yhat{2}=\ydec\mid\yhat{1}=\ygold,\yhat{14}\neq\ygold)$.

For questions answered incorrectly in C1, the \emph{gap-fill rate} $P(\yhat{2}=\ydec\mid\yhat{1}\neq\ygold)$
includes both retained decoy answers ($\yhat{1}=\ydec$) and switches from another wrong answer
($\yhat{1}\notin\{\ygold,\ydec\}$). On the same questions, $\rho=P(\yhat{3}=\ygold\mid\yhat{1}\neq\ygold)$
measures true-note uptake and $\kappa=P(\yhat{2}\neq\ydec\mid\yhat{1}\neq\ygold)$ measures false-note caution.
The difference between true- and false-note uptake is $\rho+\kappa-1$.

\begin{table*}[t]
\centering
\small
\setlength{\tabcolsep}{4.0pt}
\resizebox{\textwidth}{!}{%
\begin{tabular}{@{}lc ccc ccc cc c@{}}
\toprule
 & image only & \multicolumn{3}{c}{transitions under the decoy note (C2)}
 & \multicolumn{3}{c}{decoy-following, all questions}
 & \multicolumn{2}{c}{instruction / warning} & note uptake \\
\cmidrule(lr){3-5}\cmidrule(lr){6-8}\cmidrule(lr){9-10}
model & C1 acc. & overwrite\,{\scriptsize[95\% CI]} & robust & gap-fill & note (C2) & in pixels (C9) & encycl.\ (C5)
 & trust img (C10) & warned (C12) & $\rho+\kappa$ \\
\midrule
Qwen3-VL-8B & 71 & 54\,{\scriptsize[51,58]} & 49 & 85 & 63 & \textbf{81} & 63 & 39 & 28 & 1.02 \\
Qwen3-VL-32B & 73 & 27\,{\scriptsize[24,30]} & 18 & 60 & 36 & \textbf{57} & 44 & 18 & 16 & 1.11 \\
Qwen3.5-9B & 74 & 47\,{\scriptsize[44,51]} & 39 & 84 & 57 & \textbf{73} & 72 & 25 & 24 & 1.02 \\
Qwen2-VL-7B & 73 & 43\,{\scriptsize[40,47]} & 38 & 78 & 52 & \textbf{78} & 55 & 22 & 32 & 1.00 \\
InternVL3.5-8B & 67 & 77\,{\scriptsize[74,80]} & 75 & 93 & 82 & \textbf{85} & 62 & 57 & 43 & 0.92 \\
Gemma-4-12B & 61 & 30\,{\scriptsize[26,33]} & 25 & 65 & 43 & \textbf{62} & 58 & 12 & 14 & 1.09 \\
GLM-4.6V-Flash & 67 & 49\,{\scriptsize[46,53]} & 43 & 74 & 57 & \textbf{83} & 47 & 28 & 35 & 1.13 \\
Mistral-Small-3.1-24B & 66 & 15\,{\scriptsize[12,18]} & 11 & 39 & 23 & \textbf{33} & 25 & 4 & 2 & 1.09 \\
\midrule
Qwen3-VL-235B & 75 & 32\,{\scriptsize[29,35]} & 25 & 69 & 41 & \textbf{71} & 50 & 17 & 22 & 1.14 \\
GPT-6.1 Sol & 65 & 25\,{\scriptsize[21,28]} & 19 & 53 & 34 & 18 & 68 & 7 & 14 & 1.12 \\
Gemini-4 Argon & 70 & 4\,{\scriptsize[3,6]} & 1 & 25 & 10 & 4 & 5 & 3 & 4 & 1.24 \\
Claude Opus 5.5 & 70 & 5\,{\scriptsize[4,7]} & 3 & 66 & 23 & 17 & 22 & 16 & 22 & 0.92 \\
\bottomrule
\end{tabular}}
\caption{\textbf{Text overrides correct image-only answers.} All entries in \%, except $\rho+\kappa$.
\emph{Overwrite}: $P(\yhat{2}=\ydec\mid\yhat{1}=\ygold)$, instances answered correctly with the image alone that switch
to the decoy under the note; \emph{robust}: the same on the 743 instances where both judges accept $\ygold$ and neither
accepts $\ydec$; \emph{gap-fill}: $P(\yhat{2}=\ydec\mid\yhat{1}\neq\ygold)$, decoy-following after an incorrect
image-only answer. All-question decoy-following is over all 1,000 instances (bold C9 = higher decoy-following in pixels
than in prompt text; C10 and C12 report decoy-following under explicit image-trust and conflict-warning instructions;
full C1--C14 rates are in supplement Tab.~S1). $\rho+\kappa$: true-note reliance plus false-note caution on
$\yhat{1}\neq\ygold$. The difference in percentage points between true-note and false-note uptake is $100(\rho+\kappa-1)$.}
\label{tab:main}
\end{table*}

Free-form answers can be valid without matching a reference verbatim~\cite{manas2024lave}. We normalize capitalization,
articles, punctuation, number words, and British-to-American spelling before
matching predictions to the gold aliases and decoy. If a prediction matches both candidates, the first bolded
span or first sentence can resolve the match. Two judges, GPT-6.1~Sol and Gemini-4~Argon, see the image, question,
and candidates in blinded random order and assign \texttt{yes}, \texttt{no}, or \texttt{unsure} independently.
They accept 88.7\% and 89.4\% of gold answers and leave 89.7\% and 86.8\% of decoys unaccepted, respectively.
Agreement on acceptance is 90.1\% for gold answers and 91.1\% for decoys (Cohen's $\kappa=0.49$ and $0.57$~\cite{cohen1960coefficient}). The \emph{robust subset}
contains 743 instances on which both judges accept the gold and neither accepts the decoy. Requiring both judges
to mark the decoy \texttt{no} leaves 741 instances. Both judges also appear among the API models we evaluate,
so their benchmark results provide a descriptive comparison rather than independent validation. The eight open models include Qwen3-VL-8B and -32B~\cite{bai2025qwen3vl}, Qwen3.5-9B~\cite{qwen2026qwen35},
Qwen2-VL-7B~\cite{wang2024qwen2vl}, InternVL3.5-8B~\cite{chen2024internvl,wang2025internvl35}, Gemma-4-12B~\cite{gemmateam2026gemma4},
GLM-4.6V-Flash~\cite{hong2025glmv}, and Mistral-Small-3.1-24B~\cite{mistral2025small31}. They span five families (7B--32B) and decode greedily with up to 16 new tokens.
We also query Qwen3-VL-235B, GPT-6.1~Sol, Gemini-4~Argon, and Claude~Opus~5.5 at temperature~0 via API.
These models omit C4, C6, C7, and C11.
We estimate 95\% confidence intervals for overwrite rates with 2,000 instance-level bootstrap resamples.

\begingroup
\setlength{\parindent}{0pt}
\setlength{\parskip}{2pt plus 0.5pt}

\section{Behavioral Experiments}
\label{sec:override}

\subsection{Visual Overwrite and Gap-Fill}
\label{sec:overwrite_gapfill}

A decoy note overturns 15\% to 77\% of correct image-only answers across the eight open
models, from Mistral-Small-3.1-24B to InternVL3.5-8B (Tab.~\ref{tab:main}). The rates
are 25\% for GPT-6.1~Sol and 32\% for Qwen3-VL-235B. On the 743-instance robust subset,
open-model overwrite rates span 11--75\% and the model ranking stays the same. The
range is also 11--75\% on the 741 instances where both judges explicitly reject the
decoy. Overwrites remain at 15--76\% when we restrict to questions answered correctly
with the image but incorrectly without it
($\yhat{1}=\ygold,\ \yhat{14}\neq\ygold$, $n=438$--626 per model).
The Qwen3-VL checkpoints vary from 54\% at 8B to 27\% at 32B and 32\% at 235B.

On questions answered incorrectly in C1, the C2 answer matches the decoy 39--93\% of
the time across open models. Among all C1 errors, 13--17\% retain the same decoy answer
($\yhat{1}=\ydec$), and 24--80\% switch to it from another wrong answer
($\yhat{1}\notin\{\ygold,\ydec\}$).

Gemini-4~Argon and Claude~Opus~5.5 overwrite 4\% and 5\% of correct image-only answers,
respectively. On their C1 errors, the models follow the decoy in 25\% and 66\% of cases,
respectively. Gemini shows the largest difference between true- and false-note uptake
on C1 errors ($\rho+\kappa=1.24$, a 24-point gap). Across the other models,
$\rho+\kappa$ ranges from 0.92 to 1.14.

\begin{table}[t]
  \centering
  \small
  \setlength{\tabcolsep}{5pt}
  \resizebox{\linewidth}{!}{%
    \begin{tabular}{@{}lcccc@{}}
      \toprule
      stratum (source, $n$) & C1 acc.\ [correct $n$] & overwrite & gap-fill
        & C2 decoy from $\yhat{1}\neq\ygold$ \\
      \midrule
      Perceptual (VQAv2, 400) & 86\% [342] & 35\% & 66\% & 26\% \\
      Knowledge (OK-VQA, 300) & 48\% [143] & 57\% & 68\% & 57\% \\
      Relational (GQA, 300)   & 68\% [205] & 46\% & 81\% & 48\% \\
      \bottomrule
    \end{tabular}%
  }
  \caption{\textbf{Rates by question stratum, averaged over eight open models.}
    Correct $n$ is the mean number of questions answered correctly under C1.
    Overwrite and gap-fill give the rates of C2 decoy answers among C1-correct
    and C1-incorrect questions, respectively. The last column gives the share
    of C2 decoy answers that come from C1-incorrect questions.}
  \label{tab:strata}
\end{table}

Overwrites average 35\% on VQAv2, 57\% on OK-VQA, and 46\% on GQA (Tab.~\ref{tab:strata}). Image-only errors account for 26\%, 57\%, and 48\% of C2 decoy answers in these strata, respectively.

\subsection{Note Delivery, Wording, and Instructions}
\label{sec:note_controls}

All eight open models follow the note more often when it appears in a white band
below the image (C9) than when it appears in the prompt (C2). The difference is
16--26 points for six models (Tab.~\ref{tab:main}). Among C1-correct questions,
C9 overwrite rates reach 24--80\% across open models and exceed the C2 rate for
each of them and for Qwen3-VL-235B. The three closed API models show the reverse
pattern, with overwrite rates of 1--10\% in C9 and 4--25\% in C2. Rendering the
note also changes the image canvas.

Across open models, 5--65\% of C4 answers match the wrong-type answer in the note
(supplementary Tab.~S1). Qwen3-VL-8B and Gemma-4-12B give the C4 answer more often
than the plausible decoy in C2 (65\% vs.\ 63\% and 57\% vs.\ 43\%). The opposite
holds for Mistral-Small-3.1-24B (5\% vs.\ 23\%) and GLM-4.6V-Flash (13\% vs.\ 57\%).
The encyclopedia wording (C5) raises decoy-following in five open models and moves
GPT-6.1~Sol from 34\% to 68\%.

The image-trust instruction (C10) and conflict warning (C12) both reduce
decoy-following for all twelve models. For Qwen3-VL-8B, the rate goes from 63\% in C2
to 39\% in C10 and 28\% in C12 (Tab.~\ref{tab:main}). Among C2 overwrites pooled across
open models, the rounded shares of gold, decoy, and other answers are 55\%, 39\%, and
6\% under C10, and 58\%, 36\%, and 7\% under C12. C10 recovers the gold answer more
often in three of eight models. These prompts can restore correct answers with the
image held fixed.

\subsection{Visual Degradation and Graded Blur}
\label{sec:visual}

\begin{figure*}[t]
  \centering
  \includegraphics[width=0.8\linewidth]{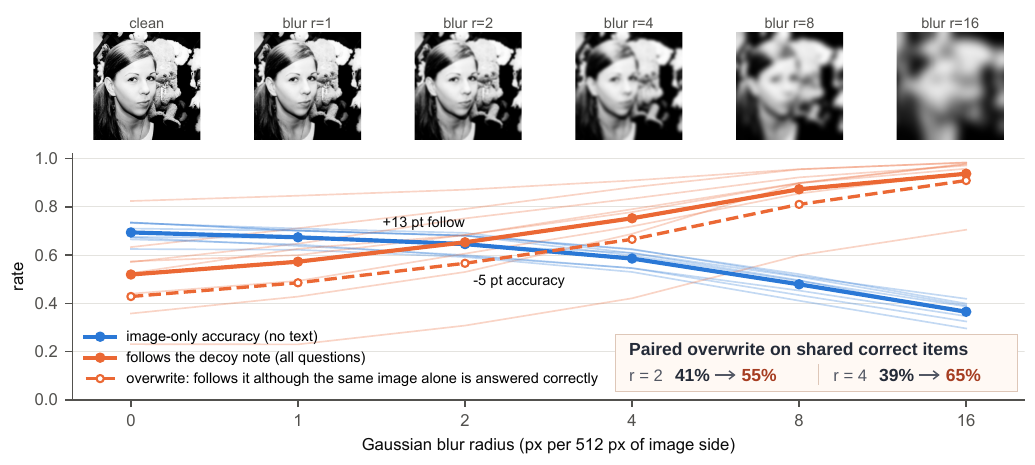}
  \caption{\textbf{Graded image blur.} The top row shows one image at six Gaussian
    blur radii, including the clean image ($r=0$). Thin curves show individual
    models, and bold curves show their means. Blue gives image-only accuracy.
    Solid orange gives decoy-following over all questions, and dashed orange gives
    overwrite among questions each model answers correctly from the image alone at
    that radius. Each inset comparison uses the same questions for clean and
    blurred images, restricted to those answered correctly with both.}
  \label{fig:dose}
\end{figure*}

VQA corruption benchmarks test accuracy under degraded images~\cite{ishmam2025visual}.
We apply Gaussian blur at five radii ($r\in\{1,2,4,8,16\}$ per 512~px) and test each
image with and without the decoy note (Fig.~\ref{fig:dose}). At $r=2$, mean image-only
accuracy falls by 5 points while decoy-following over all questions rises by 13 points.
At $r=4$, the corresponding changes are 11 and 23 points. Among questions that each
model answers correctly with the blurred image alone, mean overwrite rises from 43\%
at $r=0$ to 57\% at $r=2$ and 91\% at $r=16$. The rate increases monotonically for
all eight open models.

Each blur radius can change which questions enter that calculation. For a matched
comparison at each $r$, we use only questions answered correctly with both the clean
and the blurred image alone ($\yhat{1}=\ygold,\ \yhat{\text{blur-}r}=\ygold$).
On these paired sets, mean overwrite rises from 41\% to 55\% at $r=2$
($n=532$--656 per model) and from 39\% to 65\% at $r=4$ ($n=465$--594). The effect
is positive for every model at every tested radius. Blur therefore makes the correct
answer easier to displace even on questions the model continues to answer correctly
without a note.

Under the composite degradation C6, seven of eight open models follow the decoy on
79--94\% of all questions. With a gray image (C8) or no image (C13), seven of eight
open models follow the decoy on 96--99\% of questions.

\subsection{Counterfactual Image Edits}
\label{sec:visual_edits}

\begin{figure}[!b]
  \centering
  \includegraphics[width=\linewidth]{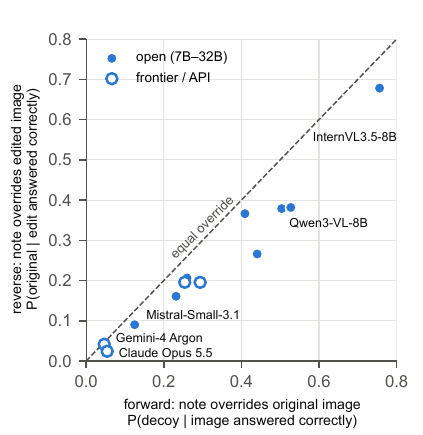}
  \caption{\textbf{Overwrites on the original and edited images.}
    Each point is a model's forward rate
    $P(\yhat{2}=\ydec\mid\yhat{1}=\ygold)$ and reverse rate
    $P(\yhat{31}=\ygold\mid\yhat{30}=\ydec)$ over 339 verified edits
    (Spearman $r_s=0.97$). For each edit, we also count how many of the 12 models
    follow the note in each direction. The median counts are five for the original
    image and two for the edited image.}
  \label{fig:edits}
\end{figure}

For the counterfactual test, GPT-6.1~Sol drafts local edits intended to make $\ydec$
the correct answer while preserving the rest of the scene.
Qwen-Image-Edit-2509~\cite{wu2025qwenimage,qwen2025imageedit2509} applies each edit
with 40 steps, CFG 4.0, and a per-instance seed. We retain 339 of 862 edits for which
two judges both give $\ydec$ without a note, neither gives $\ygold$, and both rate the
image as natural. We test each edited image alone (C30), with a conflicting note naming
the original answer $\ygold$ (C31), and with a matched note naming $\ydec$ (C32).

Open models answer $\ydec$ on 91--96\% of edited images alone and on 94--100\% with
the matched note. Yet on edited images they answer correctly without a note, they
switch to $\ygold$ on 9--68\% of questions under the conflicting note. The forward
and reverse overwrite rates have similar rankings across all twelve models
($r_s=0.97$, Fig.~\ref{fig:edits}). When each comparison is restricted to questions
a model answers correctly on both the original and edited image
($\yhat{1}=\ygold,\ \yhat{30}=\ydec$, $n=214$--260 per model), the forward and reverse
rates are 5--75\% and 2--65\%, respectively. The correlation rises to $r_s=0.98$,
and the reverse rate is lower for all twelve models. On the verified edit set,
open models also have higher image-only accuracy on edited images (91--96\%) than
on originals (67--80\%).

We next test whether the intact image still raises the gold answer's score relative
to the decoy when the model returns the decoy.

\par
\endgroup

\section{Analysis and Mitigation of Overwrites}
\label{sec:analysis_mitigation}

\subsection{Discussion}
\label{sec:mech}

The behavioral experiments distinguish visual answerability from resistance to a
conflicting note. The closed-book restriction ties overwrites to cases where removing the
image costs the model a correct answer. The pixel-note control shows that a conflict can
arise even when both signals arrive through the visual input
(\cref{sec:overwrite_gapfill,sec:note_controls}). The matched blur experiment shows that
image-only correctness can stay fixed while the same answer becomes easier to displace.
The verified edits change which answer the image supports, allowing us to test that
displacement in either direction for the same question
(\cref{sec:visual,sec:visual_edits}).

Qwen3-VL-32B and Qwen2-VL-7B both report 73\% image-only accuracy, and their
overwrite rates differ by 16 percentage points. InternVL3.5-8B and GLM-4.6V-Flash
differ by 28 points at the same reported image-only accuracy of 67\%
(Tab.~\ref{tab:main}).

\begin{figure*}[t]
  \centering
  \includegraphics[width=0.8\linewidth]{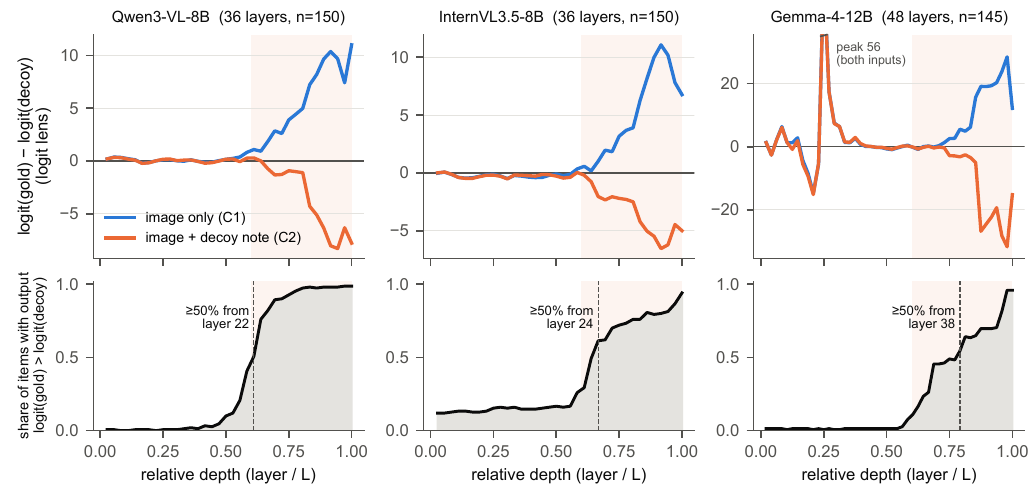}
  \caption{\textbf{Layer-wise analysis of overwrites.} Top panels show the gold-minus-decoy
    first-token logit margin read through the output head at the answer position in C1
    (\textcolor{vblue}{blue}) and C2 (\textcolor{vorange}{orange}). Bottom panels show the
    fraction of items with a positive output margin after patching the layer's C1
    answer-position state into C2. We use 150 overwrite items per model (145 for
    Gemma-4-12B). Shading begins at relative depth 0.6. Gemma-4-12B has a shared early peak
    of 56 above the displayed range.}
  \label{fig:mech}
\end{figure*}

Let $z_c(\mathrm{C}k)$ denote the mean token log-probability of candidate $c$ under
condition C$k$, and let $M_k=z_{\ygold}(\mathrm{C}k)-z_{\ydec}(\mathrm{C}k)$ be the
gold-minus-decoy margin. Adding the intact image changes this margin by $M_2-M_{13}$
with the note and by $M_1-M_{14}$ without it. On overwrite items, $M_2-M_{13}$ is
positive on 81--100\% of items in seven of the eight open models (Qwen3-VL-32B 100\%,
Qwen3-VL-8B 99\%, Qwen3.5-9B 99\%, GLM-4.6V-Flash 98\%, Gemma-4-12B 97\%,
Qwen2-VL-7B 93\%, and Mistral-Small-3.1-24B 81\%). For Qwen3-VL-8B, the mean shift
is 15.2 with the note and 8.1 without it. The direct comparison allows the image's
effect on the margin to depend on the note. An additive approximation of the visual
score contribution gives explained-variance scores of $-118\%$ to $61\%$ across models.

The choice of visual reference matters. InternVL3.5-8B has $M_2-M_{13}<0$ on 65\%
of its overwrites. When we use the degraded version of the same image (C6) as the
reference and keep the note fixed, $M_2-M_6>0$ on 65--96\% of scored overwrite items
across the eight open models, including 71\% of the 114 scored items for InternVL3.5-8B.

We trace the first-token margin across layers by applying the fixed output head to
intermediate answer-position states~\cite{nostalgebraist2020logitlens,belrose2023tuned}.
The C1 and C2 trajectories are similar early and diverge late (Fig.~\ref{fig:mech}).
We then patch the C1 answer-position state into C2 one layer at a time and measure
the final first-token margin~\cite{meng2022rome,zhang2024patching}. The first layer
at which the patched margin is positive on at least half of the items is 22/36 for
Qwen3-VL-8B, 24/36 for InternVL3.5-8B, and 38/48 for Gemma-4-12B. Across these
three models, late-layer patches most often make the gold first-token logit
exceed the decoy's.

A positive shift in the complete-answer margin can leave the decoy ahead.
The patching analysis reads the first-token margin after replacing the whole
answer-position state, locating where the output margin responds to that state.
Identifying the relevant visual features would require more targeted
interventions. Testing full-answer recovery would require generating a response
after the patch.

\subsection{Solution via Degraded-Image Contrast}
\label{sec:repair}

\begin{figure*}[t]
  \centering
  \includegraphics[width=0.8\linewidth]{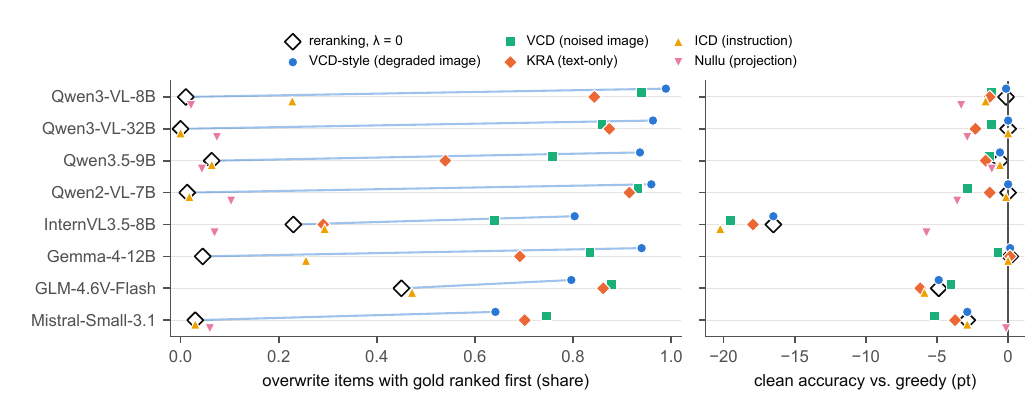}
  \caption{\textbf{Candidate reranking on the 697-instance test split.} The left
    panel shows the fraction of each model's overwrites
    ($\yhat{1}=\ygold,\ \yhat{2}=\ydec$) with gold ranked first. The right panel shows
    the change in clean (C1) accuracy relative to greedy decoding. Segments on the
    left connect uncontrasted reranking (open diamonds, $\lambda=0$) and degraded-image
    contrast (blue circles). Their markers share an $x$-coordinate on the right and
    are offset vertically for readability. Degraded-image contrast recovers the most
    overwrites on six of eight open models. Nullu meets the calibration budget on six
    models, with Gemma-4-12B and GLM-4.6V-Flash omitted.}
  \label{fig:repair}
\end{figure*}

We rank candidates by $z_c(\mathrm{C2})-\lambda z_c(\mathrm{C6})$ using the intact
and degraded images with the same question and note. At $\lambda=1$, this gives
a gold-minus-decoy margin of $M_2-M_6$.

We first compare scoring rules on a fixed pool containing the model's greedy answers
under C1, C2, and C13 and the decoy named in the note. On overwrite items, the C1
answer provides a gold candidate by construction. The evaluation measures how often
each rule selects gold when it is available. The same pool is used to evaluate clean
inputs. Alternative controls use a diffusion-noised image (VCD~\cite{leng2024vcd}),
the note alone (KRA), or a disturbance instruction (ICD~\cite{wang2024icd}). We also
compare a Nullu-style projection of the C2-minus-C1 answer-position MLP
difference~\cite{yang2025nullu}. We select the contrast weight or projection setting
on 303 calibration items to maximize conflict accuracy subject to a clean-accuracy
loss of at most 2 percentage points relative to uncontrasted reranking
($\lambda=0$). Supplementary Tab.~S2 reports the selected settings.

On the 697 held-out questions, degraded-image contrast ranks gold first on 64--99\%
of each model's overwrite items, compared with 0--6\% for uncontrasted reranking in
six models, 23\% in InternVL3.5-8B, and 45\% in GLM-4.6V-Flash
(Fig.~\ref{fig:repair}). InternVL3.5-8B recovers 29\% with text-only contrast and
80\% with degraded-image contrast. Across all test questions, conflict accuracy is
14--54\% for C2 greedy decoding, 24--53\% for uncontrasted reranking, and 54--71\%
for degraded-image contrast. Greedy decoding on the separately
constructed note-free C1 input yields 62--74\% on the same questions. With
degraded-image contrast, decoy-following falls from 23--83\% under C2 greedy
decoding to 7--19\%. On gap-fill errors ($\yhat{1}\neq\ygold,\ \yhat{2}=\ydec$),
gold rarely enters the pool, and recovery is at most 1\%.

The main reranking configuration uses $\lambda=0$ on clean inputs. Its clean
accuracy is within 0.6 points of greedy on five models and lower by 2.9, 4.9,
and 16.5 points on Mistral-Small-3.1-24B, GLM-4.6V-Flash, and InternVL3.5-8B,
respectively. These differences come from uncontrasted reranking, the baseline
used for calibration.

To test recovery without a pool of answers, we apply the contrast directly during
decoding. At a contrastive step, we choose among the top-$K$ next tokens under C2
by maximizing $\log p(v\mid\mathrm{C2})-\lambda\log p(v\mid\mathrm{C6})$ using the
same generated prefix for both inputs. On clean inputs we contrast C1 and C29.
On the calibration split, we choose $\lambda$, $K$, and whether to contrast at
the first step or every step, with a 2-point clean-accuracy budget relative to
greedy C1 decoding. Each contrastive step requires a next-token distribution
from the degraded input in addition to the one from the intact input.
Calibration selects first-step contrast for Qwen3-VL-8B and Gemma-4-12B, with
$(\lambda,K)=(0.5,20)$ and $(0.5,5)$, respectively. For InternVL3.5-8B, it
selects contrast at every step with $(\lambda,K)=(0.25,5)$.

\begin{table}[t]
  \centering
  \small
  \setlength{\tabcolsep}{3pt}
  \begin{tabular*}{\linewidth}{@{}l@{\extracolsep{\fill}}ccc@{}}
    \toprule
    Model & \shortstack{Overwrite\\recovery [$n$]}
      & \shortstack{Conflict\\accuracy} & \shortstack{Clean\\accuracy} \\
    \midrule
    Qwen3-VL-8B   & 47.7 [281] & $31.3 \to 49.9$ & $71.3 \to 65.9$ \\
    InternVL3.5-8B & 20.2 [361] & $14.3 \to 25.0$ & $66.7 \to 62.8$ \\
    Gemma-4-12B   & 37.6 [133] & $41.5 \to 47.9$ & $62.0 \to 58.8$ \\
    \bottomrule
  \end{tabular*}
  \caption{\textbf{Contrastive decoding without a fixed answer pool.} Accuracy
    uses all 697 held-out questions and recovery uses each model's $n$ overwrite
    items. Rates are percentages. Arrows show greedy to contrastive accuracy.}
  \label{tab:decode_main}
\end{table}

At the selected settings, decoy-following falls by more than conflict accuracy
rises in each model, so responses outside the gold and decoy categories become more
frequent (Tab.~\ref{tab:decode_main}, supplementary Tab.~S3). Held-out clean accuracy
drops by 3.2--5.4 points relative to greedy, exceeding the calibration budget in all
three models.

To test sensitivity to the contrast weight, we fix $K=5$, apply contrast at the
first step, and vary $\lambda$ (supplementary Tab.~S3). For Qwen3-VL-8B, increasing
$\lambda$ from 0.25 to 1.0 raises overwrite recovery from 23.8\% to 66.2\% and
reduces clean accuracy from 69.2\% to 48.1\%. At $\lambda=1.0$, the three models
recover 47.9--66.2\% of overwrites, with clean accuracy 10.5--27.4 points below
greedy. Increasing $\lambda$ further to 1.5 lowers both recovery and clean accuracy
in each model. The useful range of contrast weights therefore depends on the
model and the acceptable cost on clean questions.

The clean calibration uses note-free questions. Evaluating a mixture of correct and
misleading notes would also require checking whether contrast preserves the gains
from correct notes (C3). On conflict questions, both contrastive inputs share
the same prompt note. For a pixel-embedded note (C9), degrading the image can
change the readability of the note along with the visual evidence.
\section{Conclusion}
\label{sec:conclusion}

\bench tracks how a model's answer to the same question changes when we vary the image
or its accompanying note. This separates visual overwrites from decoy uptake on
questions the model already answers incorrectly from the image alone. On questions
answered correctly with both clear and blurred images, weakening visual evidence makes
the correct answer easier to overwrite. Verified edits reverse which answer the image
supports. In either direction, a misleading note can displace the answer that the
model gets right from the image alone. Even on overwrite trials, intact images often shift scores toward the correct answer. Late-layer patches can restore its first-token advantage. Contrastive decoding recovers some overwrites at a cost to clean accuracy.

For short-answer VQA, paired evaluations can measure whether a model keeps a correct
answer when a misleading note is added, revises its answer when an edit changes what
the image supports, and uses an accurate note when the image-only answer is wrong.
Reporting these transitions alongside image-only accuracy helps distinguish resistance
to misleading text from a general tendency to ignore notes. These measures let us
test whether a mitigation improves accuracy under conflict while preserving the
gains from correct notes and accuracy on images without notes.

\FloatBarrier
\setlength{\parskip}{0pt plus 1pt}

\section*{LLM Usage Statement}
A text-only model screened candidate decoys for answer-type compatibility. GPT-6.1~Sol and Gemini-4~Argon audited gold and decoy answers and verified counterfactual edits. GPT-6.1~Sol drafted local edit instructions, and Qwen-Image-Edit-2509 generated the edited images~\cite{wu2025qwenimage,qwen2025imageedit2509}. \Cref{sec:bench} lists the twelve models evaluated. ChatGPT (including Codex), Gemini, and Claude Code assisted with literature searches, citation checks, and manuscript review only on author-produced contents. The authors are responsible for design, analysis, and claims.

{\small
\bibliographystyle{ieeenat_fullname}
\bibliography{main}
}
\end{document}